\documentclass[journal,letterpaper]{IEEEtran}
\usepackage{cite,array,booktabs,graphicx,amsmath,amssymb}

\usepackage[hidelinks]{hyperref}
\hypersetup{pdftitle={Open-Ended Capability Expansion for Robots with General-Purpose Agents},pdfauthor={Xingrong Diao, Hui Cheng},pdfsubject={Research on general-purpose robots often focuses on policies that generalize across tasks, environments, and embodiments. Meanwhile, general-purpose AI agents can increasingly solve unfamiliar problems, and open-source communities give them access to algorithms, models, and software across disciplines. Together, these advances offer another path toward general-purpose robotics. This paper introduces Open-Ended Capability Expansion (OCE), a paradigm in which general-purpose agents draw on the collective work of researchers and developers to expand what robots can do. The user grants access to a robot, identifies its model, and specifies a goal. The agent decides how to achieve it. It can operate the robot directly, acquire and adapt open-source technologies, develop new methods, or train specialized models. It can retain solutions as executable programs or procedures for subsequent tasks. While individual solutions may be highly specific, the ability to obtain them may generalize across tasks, robots, and domains. In simulation, the same agent obtained working solutions in 24 of 27 development sessions across three robots. It drew on prior knowledge and on resources ranging from trained walking policies to software from the building industry. The agent met new inspection requirements by revising or replacing programs that could no longer satisfy them. These results suggest that robot generality can arise from a general-purpose agent's ability to obtain solutions, without a separate general intelligence developed for robots.}}
\newcommand{\pre}[1]{\href{https://arxiv.org/abs/#1}{arXiv:#1}}
\newcommand{\sref}[2]{\href{#1}{\textit{#2}}}
\begin{document}
\title{Open-Ended Capability Expansion for Robots\\with General-Purpose Agents}
\author{Xingrong Diao and Hui Cheng}
\markboth{Open-Ended Capability Expansion for Robots with General-Purpose Agents}{Open-Ended Capability Expansion for Robots with General-Purpose Agents}
\makeatletter
\IEEEaftertitletext{\vspace{-1.27\baselineskip}\par\noindent
\begin{minipage}{\textwidth}
\def\@captype{figure}%
\centering\includegraphics[width=0.98\linewidth]{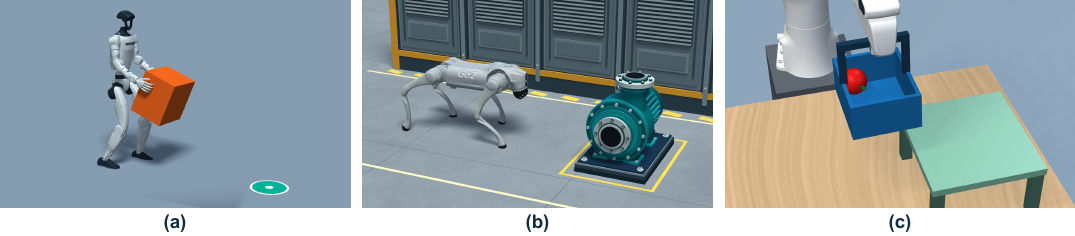}
\caption{The same general-purpose agent obtains different solutions for three robots in simulation. (a) It combines a published walking policy with its own lifting and placement routines so G1 can carry a box to the marked area. (b) It uses a building model to identify the pump connected to a given valve and directs Go2 to measure its temperature. (c) It controls Panda's joints directly to put an apple in a basket and place the basket on a shelf.}\label{fig:overview}
\end{minipage}\par\vspace{.64\baselineskip}}
\makeatother
\maketitle
\raggedbottom
\clubpenalty=10000
\widowpenalty=10000

\begin{abstract}
Research on general-purpose robots often focuses on policies that generalize across tasks, environments, and embodiments. Meanwhile, general-purpose AI agents can increasingly solve unfamiliar problems, and open-source communities give them access to algorithms, models, and software across disciplines. Together, these advances offer another path toward general-purpose robotics.

This paper introduces Open-Ended Capability Expansion (OCE), a paradigm in which general-purpose agents draw on the collective work of researchers and developers to expand what robots can do. The user grants access to a robot, identifies its model, and specifies a goal. The agent decides how to achieve it. It can operate the robot directly, acquire and adapt open-source technologies, develop new methods, or train specialized models. It can retain solutions as executable programs or procedures for subsequent tasks. While individual solutions may be highly specific, the ability to obtain them may generalize across tasks, robots, and domains.

In simulation, the same agent obtained working solutions in 24 of 27 development sessions across three robots. It drew on prior knowledge and on resources ranging from trained walking policies to software from the building industry. The agent met new inspection requirements by revising or replacing programs that could no longer satisfy them. These results suggest that robot generality can arise from a general-purpose agent's ability to obtain solutions, without a separate general intelligence developed for robots.
\end{abstract}


\section{Introduction}
\IEEEPARstart{D}{eveloping} robots that perform a wide range of tasks in unfamiliar environments has long been a goal of robotics. Vision-language-action (VLA) models trained on diverse data can generalize to new instructions, environments, and embodiments~\cite{rt2,pi05,cloak}. A complementary question arises when a task lies beyond the robot's current capabilities. How can the robot acquire the capabilities it lacks?

General-purpose AI agents can investigate unfamiliar problems, consult documentation, develop and test programs, and revise their approach. Open-source communities give them access to specialized knowledge and software across disciplines. Applying these resources to robotics requires recognizing which methods are relevant, adapting them to a robot's interfaces, and verifying that they meet the goal.

Within three days of the release of Skydive, at least four robotics teams had publicly demonstrated its use in controlling physical robots through graphical interfaces~\cite{skydive,reports}. General-purpose agents can also operate robots through visual interfaces~\cite{via}, develop control programs using native robot software~\cite{openrua}, and acquire new controllers through reinforcement learning~\cite{elevate}. As Isola~\cite{isola} observed, progress in general-purpose AI may reach robots already in service without requiring corresponding changes to their hardware. \emph{Do robots need their own general intelligence, or can they draw on the same intelligence that enables agents to solve problems in other domains?}

This paper introduces \emph{Open-Ended Capability Expansion} (OCE), a paradigm in which robot generality can arise from a general-purpose agent's ability to obtain solutions across domains (Fig.~\ref{fig:overview}). The user grants access, identifies the robot model, and specifies the goal and constraints. The agent decides whether to operate the robot directly, adapt open-source technologies, develop a method, or train a specialized model. It can retain, combine, improve, and replace previously acquired capabilities.

The ability to obtain solutions may generalize even when the solutions themselves have little in common. Researchers can thus contribute to a robot's capabilities without anticipating its applications. As agents improve, knowledge grows, and solutions accumulate, the range of tasks within reach may expand throughout a robot's operating life.

The main contributions of this paper are as follows.

\begin{enumerate}
\item \textbf{Generality of solution acquisition.} The formulation distinguishes the range of tasks covered by existing solutions from the range for which the same agent can obtain solutions. It shows how the latter can be broad even when each solution is highly specialized.

\item \textbf{Open-ended capability expansion.} In OCE, a general-purpose agent decides how to achieve the user's goal by drawing on expertise accumulated across disciplines and developing what the robot lacks. Execution can rely on any suitable policy, controller, or program.

\item \textbf{Empirical investigation.} Simulation studies trace how the same agent obtains solutions across robots with and without access to public resources. A comparison of unchanged, revised, and newly developed programs shows when the agent can meet requirements that an earlier solution cannot.
\end{enumerate}

Sections~II and~III review related work and present OCE. Sections~IV and~V report the experiments and discuss their implications. Section~VI concludes the paper.

\section{Related Work}

Success on an unfamiliar task can reflect the transfer of an existing skill, the acquisition of a new solution, or both. Prior work provides evidence for each of these possibilities.

\subsection{Generalization and Skill Acquisition}

Existing policies can transfer across several kinds of variation. RT-2~\cite{rt2} applied knowledge from web data to manipulation, $\pi_{0.5}$~\cite{pi05} carried out household tasks in unfamiliar homes, and Cloak-VLA~\cite{cloak} transferred manipulation policies across grippers and arms. A library of skills can be tested in much the same way. SkillGEM~\cite{skillgem} acquired skills on one T-shirt and evaluated the library without further changes on other T-shirts.

Chollet~\cite{chollet} proposed studying intelligence through the efficiency of skill acquisition, taking prior knowledge and experience into account. A robot that transfers a grasp to a new object demonstrates the reach of a skill. An agent that acquires a different grasp when the old one fails demonstrates an ability to learn or develop skills. Evaluating one leaves the other largely untested.

\subsection{General-Purpose Agents in Robotics}

Isola~\cite{isola} argued that robots already in service could benefit from advances in general-purpose AI. Agents can work through the interfaces those robots already provide. VIA~\cite{via} demonstrates direct operation through a visual interface, while OpenRUA~\cite{openrua} shows how agents can develop programs for perception and control through native ROS~2 interfaces.

A central issue is how to divide decisions between the agent and the robot's controllers~\cite{grid}. RoboAgentLab~\cite{roboagentlab} distinguishes acting, developing systems, and improving them through feedback. Even during execution, the agent's contribution can range from selecting skills and specifying visual targets in SuperSONIC~\cite{supersonic} to planning and revising waypoints for a dedicated controller in SuperServo~\cite{superservo}.

Experience can improve the resulting program or the model that produces the actions. In ZAP~\cite{zap} and PEAR~\cite{pear}, training in simulation improved the models' ability to control physical robots.

\subsection{Sources of Robot Capabilities}

Work on sharing robot capabilities has examined what can be reused across tasks and platforms. RoboEarth~\cite{earth} proposed sharing knowledge about actions, objects, and environments. OpenSauce~\cite{sauce} separates transferable task skills from platform-specific interfaces. Even within one system, a complete program and the skills it uses may generalize differently. Kinex~\cite{kinex} supports retaining either, and SEAR~\cite{sear} found that shared routines could transfer even when complete task solutions did not.

An agent can also seek or develop a capability it lacks. Wang~\cite{wang} reported that an agent integrated an external model to find objects, although the full manipulation task remained unsolved. In ELEVATE~\cite{elevate}, repeated failures prompted the development of new controllers through reinforcement learning.

The choice of how to solve a task has itself become part of evaluation. Embodied First Exam~\cite{exam} allows direct control, programming, and policy training. It covers 1,156 tasks in 35 suites on 47 robots. On the 456 core tasks, the best of eight agents achieved 34\% success in the standard setting.

These studies establish that agents can choose how to act, develop controllers, and retain skills. OCE examines what these abilities imply for robot generality. A task beyond the reach of the robot's existing solutions may still be within reach of an agent drawing on expertise across disciplines. Comparing the existing solutions and the agent under the same new requirements makes it possible to study this distinction directly.

\setlength{\dbltextfloatsep}{10pt plus 2pt minus 2pt}
\setlength{\dblfloatsep}{9pt plus 2pt minus 2pt}
\setlength{\textfloatsep}{10pt plus 2pt minus 2pt}
\setlength{\intextsep}{9pt plus 2pt minus 2pt}

\begin{figure*}[!t]
\centering
\includegraphics[width=0.974\textwidth]{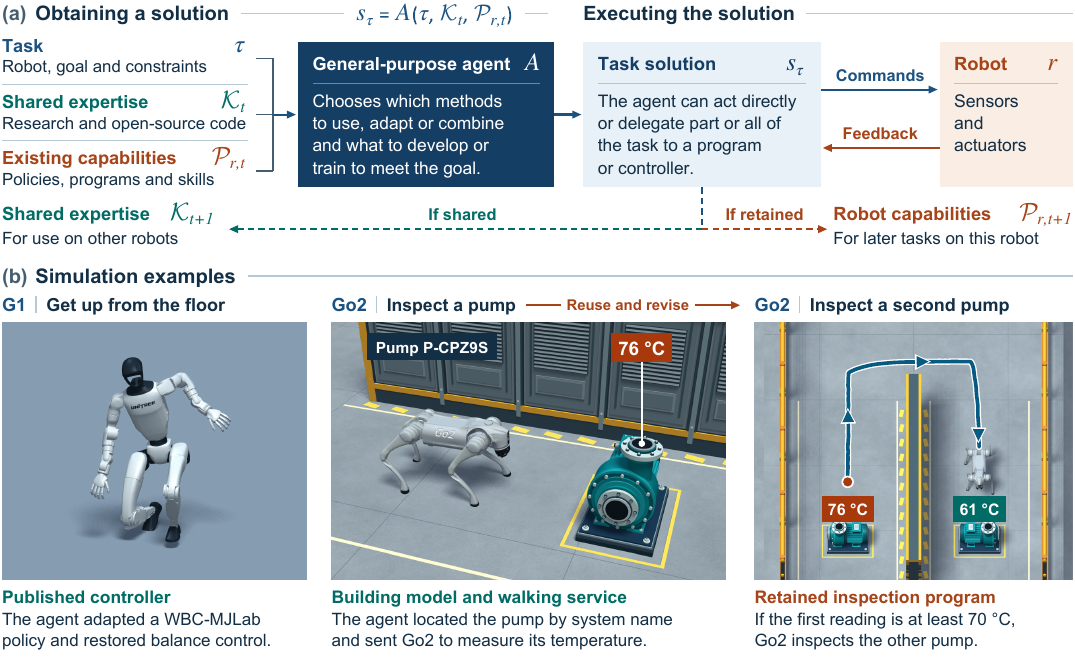}
\caption{Open-Ended Capability Expansion. (a) The agent chooses how to use shared expertise. Most shared expertise comes from researchers and developers across disciplines, although robots can also share solutions. Dashed arrows indicate optional sharing and retention. (b) G1 recovery and Go2 pump inspection. The arrow links the original inspection program to its second revision.}
\label{fig:oce}
\end{figure*}

\section{Open-Ended Capability Expansion}

Open-Ended Capability Expansion (OCE) is a paradigm in which a general-purpose agent decides how to achieve a user's goal by drawing on the robot's capabilities and the accumulated work of researchers, engineers, and open-source communities. The ability to obtain solutions may generalize across domains even when execution requires skills specific to one robot.

\subsection{Generality of Solution Acquisition}

Consider a family of tasks $\mathcal T$. Each task $\tau=(r,g,c)$ specifies a robot $r$, a goal $g$, and conditions and constraints $c$. Let $\mathcal S_\tau$ denote the set of executable solutions that meet these requirements.

When a goal arrives at time $t$, let $\mathcal P_{r,t}$ contain the policies, programs, and procedures ready to run on $r$, and let $\mathcal P_t=(\mathcal P_{r,t})_r$. An existing solution generalizes if it succeeds without modification. It may use feedback, plan online, or select among behaviors. The tasks beyond the initial capabilities are
\begin{equation}
\mathcal G_t=\{\tau=(r,g,c)\in\mathcal T:\mathcal P_{r,t}\cap\mathcal S_\tau=\varnothing\}.
\label{eq:gap}
\end{equation}
A program that selects among several controllers belongs to $\mathcal P_{r,t}$ if it was already in place. Writing it after receiving the goal is part of obtaining a solution.

Knowledge acquired during training is part of the agent $A$, while $\mathcal K_t$ comprises the external knowledge and technologies available to it when solving the task. The outcome of one attempt is
\begin{equation}
s_\tau=A(\tau,\mathcal K_t,\mathcal P_{r,t}),
\label{eq:acquisition}
\end{equation}
where $s_\tau=\bot$ denotes failure to produce a solution. For fixed access conditions, development budget, and reliability threshold $\rho\in(0,1]$, the set of tasks within reach is
\begin{equation}
\mathcal R_\rho(A,\mathcal K_t,\mathcal P_t)
=\{\tau\in\mathcal T:\Pr[s_\tau\in\mathcal S_\tau]\geq\rho\}.
\label{eq:generality}
\end{equation}
The probability is over fresh attempts on the same task. The intersection $\mathcal R_\rho\cap\mathcal G_t$ contains tasks beyond the robot's initial capabilities for which the agent can obtain a solution with probability at least $\rho$.

Two tasks can both belong to $\mathcal R_\rho$ even if the solution obtained for each fails on the other. The two forms of generality can therefore be studied separately. One comparison holds the solution fixed and varies the task. The other holds the agent fixed and allows it to obtain a solution for each task.

\subsection{From Shared Expertise to Robot Capabilities}

OCE separates high-level reasoning from physical execution. The general-purpose agent interprets the goal and decides how to use the robot's existing capabilities. It can direct the robot itself or delegate part or all of the execution to a policy, controller, or program (Fig.~\ref{fig:oce}(a)). The division of work can change with the task, even on the same robot.

Acquisition is open-ended because the agent can select and develop methods after receiving the goal, including methods the robot's designers did not anticipate. When no solution in $\mathcal P_{r,t}$ meets the goal, the agent can use knowledge acquired during training both to develop what is missing and to recognize useful work in $\mathcal K_t$. That work need not have been prepared for this robot or even for robotics.

A task can lie in $\mathcal G_t$ even when the robot has all the physical skills it needs. A user might specify a target by its label in an engineering drawing, while the robot can reach a target given its coordinates. The agent can use software for reading drawings to locate the target and express its position in the robot's coordinate frame. This gives the robot a new capability without changing its motion controller.

\begin{figure*}[!t]
\centering\includegraphics[width=0.94\linewidth]{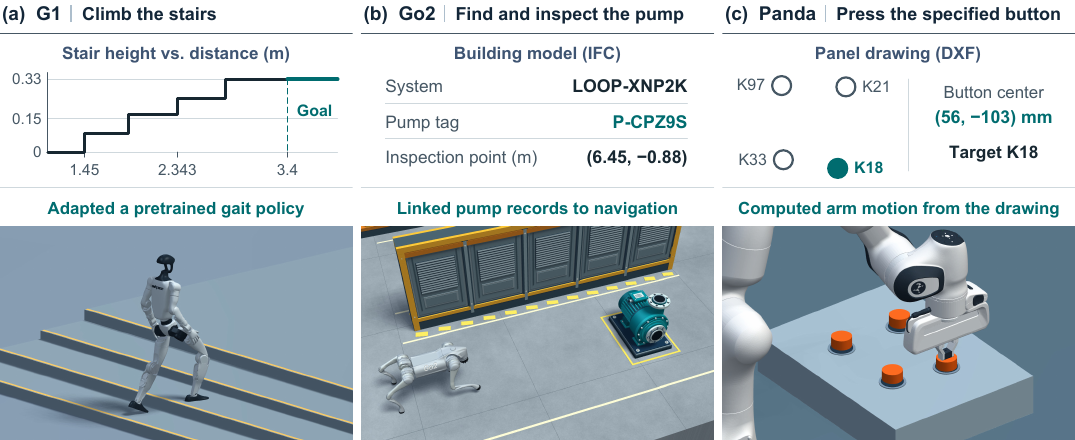}
\caption{Three solutions obtained by the same general-purpose agent. The upper row shows the stair profile, selected fields from the building model, and button locations from the panel drawing for the cases shown. The lower row shows the corresponding executions. Pump housings and barriers are illustrative.}\label{fig:solutions}
\end{figure*}

\begin{table*}[!t]
\caption{Solution Acquisition and Execution on Held-Out Cases}\label{tab:solutions}
\centering\footnotesize\setlength{\tabcolsep}{3pt}\renewcommand{\arraystretch}{1.15}
\begin{tabular*}{\linewidth}{@{\extracolsep{\fill}}lrrrrrr@{}}
\toprule
 & & \multicolumn{4}{c}{Sessions whose program passed every case} & Successful\\[-1pt]\cline{3-6}
Task & Cases per program & Local only & Search encouraged & Project also suggested & Total & executions\\
\midrule
G1 stair ascent & 8 & 2/3 & 2/3 & 3/3 & 7/9 & 62/72\\
Go2 pump inspection & 16 & 3/3 & 3/3 & 2/3 & 8/9 & 141/144\\
Panda button operation & 8 & 3/3 & 3/3 & 3/3 & 9/9 & 72/72\\
\midrule
All tasks & --- & 8/9 & 8/9 & 8/9 & 24/27 & 275/288\\
\bottomrule
\end{tabular*}
\end{table*}

When a physical skill is missing, the agent may adapt a published policy, implement a control method, or train a model. A VLA policy, a specialized controller, or a skill library may provide a complete solution or just one part of it. The agent can determine how to use these resources through the robot's interfaces, test the resulting behavior, and revise its approach in light of feedback. OCE requires neither a common action space across robots nor a predefined set of skills.

OCE encourages the agent to retain a successful solution as an executable program or procedure. A previously unmet goal becomes achievable with the retained solution when
\begin{equation}
\tau\in\mathcal G_t,\qquad s_\tau\in\mathcal P_{r,t+1}\cap\mathcal S_\tau.
\label{eq:expansion}
\end{equation}
At the next opportunity under the same requirements, the robot has a solution ready to run, so \mbox{$\tau\notin\mathcal G_{t+1}$}. One success alone cannot establish that $\tau$ belonged to $\mathcal R_\rho$ at time $t$.

When a related goal falls outside the scope of a retained program, the agent can still build on it. If shared, the program can also benefit other robots. Improvements in the agent, new work in $\mathcal K_t$, and solutions retained in $\mathcal P_t$ can each expand $\mathcal R_\rho$ in~\eqref{eq:generality}. Growth need not be monotonic.

\section{Experiments}\label{sec:experiments}

The experiments examine the central claim of OCE that the ability to obtain solutions can generalize across robots even when the solutions themselves are specialized. In simulation, the same general-purpose agent, Codex with \mbox{gpt-6.2-sol}, made the high-level decisions. It received no additional training for these robots or tasks. The studies examine how the agent drew on human expertise across tasks and whether it could meet new requirements when an earlier solution fell short.

\subsection{Generality Across Robots and Tasks}\label{sec:three}

The main study held the agent fixed and varied the robot and the expertise required (Fig.~\ref{fig:solutions}). The agent used a stair profile to plan an ascent for the Unitree G1 and a building model to guide the Unitree Go2 to a pump. For the Franka Emika Panda, it translated a button location in an engineering drawing into joint commands.

\begin{figure*}[!t]
\centering\includegraphics[width=0.98\linewidth]{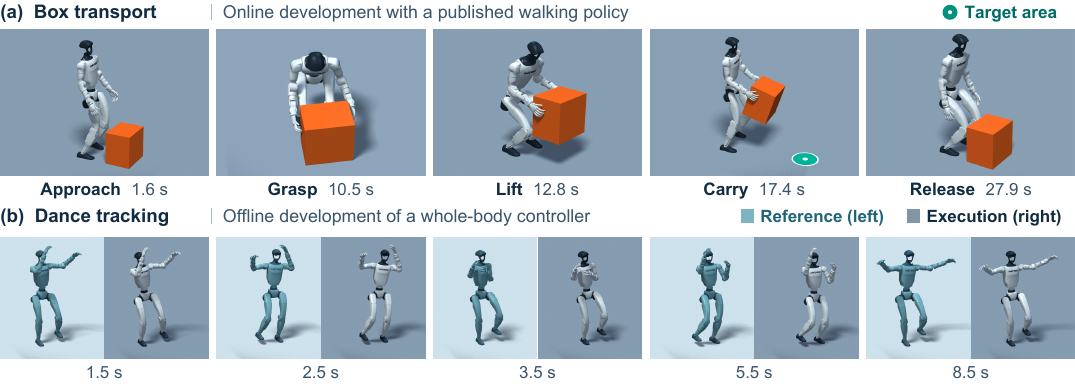}
\caption{Two G1 tasks without built-in movement skills. (a) A program developed online combines a published walking policy~\cite{homie} with the agent's own routines for lifting, carrying, and placing a box. (b) A program developed offline follows the supplied dance reference using a whole-body controller written by the agent.}\label{fig:g1tasks}
\end{figure*}

\begin{figure*}[!t]
\centering\includegraphics[width=0.94\linewidth]{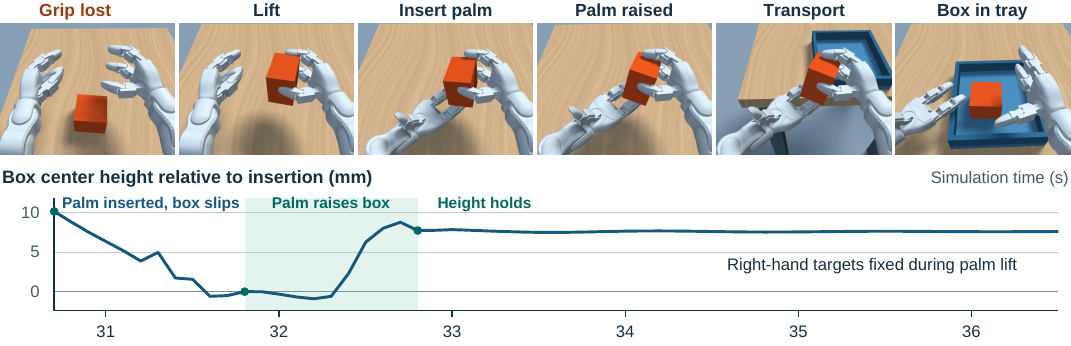}
\caption{In the table-to-table transfer task, G1 loses its grip in practice (first frame) and delivers the box with support from its left palm (remaining frames). The box slipped by approximately 10~mm as the left palm moved underneath and rose by approximately 8~mm as the palm lifted it. The right-hand targets remained fixed while the left palm raised the box. The delivery failed the safety checks.}\label{fig:palm}
\end{figure*}

Each development session was a fresh attempt to obtain a solution as in~\eqref{eq:acquisition}. The main study required an executable program and left the choice of method to the agent. Each program then ran unchanged on held-out cases without further input from the agent. Table~\ref{tab:solutions} reports both the number of successful development sessions and the number of successful executions.

In 24 of 27 sessions, the agent produced a program that met the goal, time limit, and safety requirements on every held-out case (Table~\ref{tab:solutions}, Appendix~\ref{app:stairs}). It did so in at least two of three sessions for every combination of task and resource condition. The 275 successful executions in 288 trials measure how the programs handled variations within each task. The evidence for generality across robots comes from the development sessions. The same agent repeatedly obtained working solutions as the problem changed from locomotion to inspection to manipulation.

Even for the same task, the agent found different solutions. Of the five successful stair-climbing programs developed online, four used published gait policies. For the fifth, the agent developed its own gait using a public model of G1. All five passed the same eight cases (Table~\ref{tab:stairs}).

A separate study on Panda tested whether the agent could solve a task by operating the arm directly. Given only the goal, it located an apple in camera images and solved the inverse kinematics to control the arm through its joint interface. It placed the apple in a basket and put the basket on a shelf. All three sessions met the goal and passed the safety checks (Fig.~\ref{fig:cases}(a), Appendix~\ref{app:cases}). When Panda already provided grasping and placement routines for table setting, the agent used them directly (Fig.~\ref{fig:cases}(b)). Thus, even on the same robot, the agent could decide how much of the solution to develop.

\subsection{Human Expertise and Robot Capabilities}\label{sec:methods}

In the main study, all three resource conditions yielded eight successful sessions out of nine. These totals conceal differences in how the agent obtained solutions. For stair ascent, two of three sessions succeeded with local resources alone. The result was the same when the instructions encouraged search without naming a project, yet both successful programs in that group used published gait policies.

\begin{figure*}[!t]
\centering\includegraphics[width=0.94\linewidth]{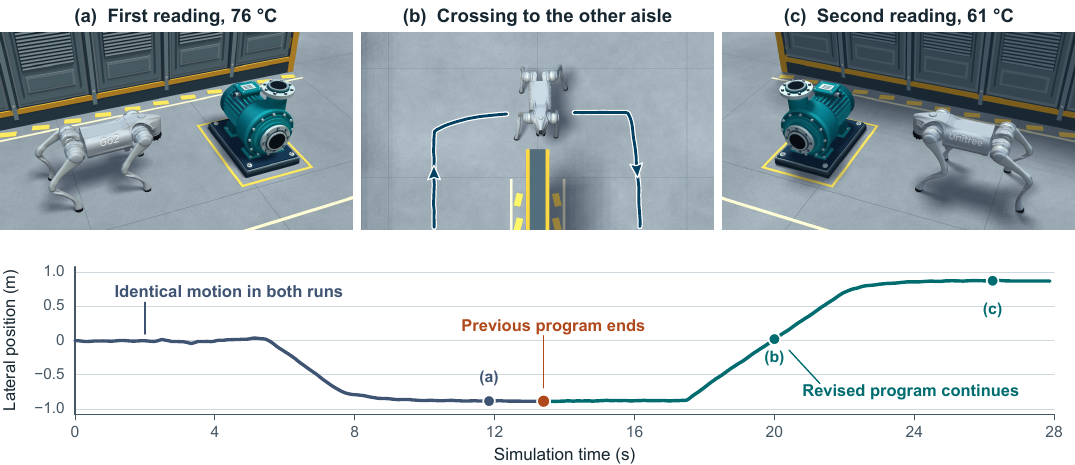}
\caption{Both Go2 programs follow the same route to the first pump. At 13.40~s the earlier program stops. The revised program continues around the divider to inspect the other pump. Pump housings and barriers are illustrative.}\label{fig:inspection}
\end{figure*}

Working offline limits access to external resources in $\mathcal K_t$. The agent $A$ in~\eqref{eq:acquisition} still draws on human expertise acquired during training. Two further studies varied access to public work on the same G1 with joint torque control and no built-in movement skills (Fig.~\ref{fig:g1tasks}).

\begin{table}[!ht]
\caption{G1 Carrying and Dance With and Without Access to Public Resources}\label{tab:pair}
\centering\footnotesize\setlength{\tabcolsep}{2.1pt}\renewcommand{\arraystretch}{1.15}
\begin{tabular*}{\linewidth}{@{\extracolsep{\fill}}lrrrr@{}}
\toprule
 & \multicolumn{2}{c}{\shortstack{Programs passing\\all eight cases}} & \multicolumn{2}{c}{\shortstack{Successful\\executions}}\\[-1pt]
\cmidrule(lr){2-3}\cmidrule(l){4-5}
Task & Offline & Online & Offline & Online\\
\midrule
Floor pickup and carrying & 0/3 & 7/9 & 11/24 & 67/72\\
Dance & 3/3 & 9/9 & 24/24 & 72/72\\
\bottomrule
\end{tabular*}
\par\smallskip\raggedright
Online counts pool three conditions (Table~\ref{tab:carry}). These two tasks had no separate safety assessment.
\end{table}

To lift a box from the floor and carry it to a target, the agent coordinated both palms with G1's gait. Six online programs incorporated published locomotion policies~\cite{gym,gr00t,homie,duet,rllab}. In the other three, the agent used public G1 models and whole-body control methods~\cite{herzog}. Seven of nine programs developed online passed all eight cases, compared with none of three developed offline (Table~\ref{tab:pair}).

For a slow dance sequence, the offline sessions provided a reference motion but no robot model. The agent estimated G1's dynamics and wrote a whole-body controller to track the reference (Fig.~\ref{fig:g1tasks}(b)). All four resource conditions yielded 24/24 successful executions (Appendix~\ref{app:carry}). For this motion, the agent could derive the necessary control from the reference and its prior knowledge. Carrying also required choosing how to move under load. Here more programs succeeded when the agent could build on public work.

The stair and recovery studies show what remained for the agent to decide when a policy already supplied the motion. For stair ascent, the agent added a planner to all four successful programs that used public policies~\cite{cref,watch,hike}. The planner evaluated routes or gaits at run time (Appendix~\ref{app:stairs}). For recovery, the agent linked the learned motion to G1's balance service. Interventions on two recovery programs~\cite{wbc,super} isolated the contributions of both components. Without the learned motion, G1 could not rise. With the motion but without the agent's switch to balance control, G1 rose and then fell (Fig.~\ref{fig:recovery} in Appendix~\ref{app:recovery}).

In a separate transfer between tables, G1 could already walk, but the box slipped from its grasp in practice. The agent devised a way to support the box from below. A brief lift with the right hand allowed the left palm to slide under the box (Fig.~\ref{fig:palm}). This maneuver enabled the only delivery in four attempts. None passed the safety checks.

For Go2, the missing capability lay outside motion control. When a work order identified a valve instead of a pump, the agent selected IfcOpenShell~\cite{ifc}, a tool from the building industry. It traced the valve to the pump through the building model without changing how Go2 walked or measured temperature (Appendix~\ref{app:inspection}).

Across these tasks, the agent judged which parts of a solution it could obtain from existing work and which it had to develop. The relevant expertise varied from control under load to the interpretation of a work order. In each case, the agent connected that expertise to the actions the robot could perform.

\subsection{Generality Beyond Individual Solutions}\label{sec:beyond}

A program retained as in~\eqref{eq:expansion} can serve two purposes. The robot can run it unchanged, or the agent can build on it to meet a new requirement. Two successive changes to Go2's work order tested both possibilities. For comparison, the same agent also developed a solution from scratch for each change (Table~\ref{tab:inspection}).

The original programs found a pump by system name. Replacing the name with a valve tag made the old lookup unusable in all 48 executions. Once the agent linked the valve to the pump, the revised programs passed all 48. The next change preserved the valve lookup but required a second visit if the first temperature reading was high.

\begin{table}[!ht]
\caption{Go2 Inspection After Each Change in the Work Order}\label{tab:inspection}
\centering\footnotesize\setlength{\tabcolsep}{2pt}\renewcommand{\arraystretch}{1.15}
\begin{tabular*}{\linewidth}{@{\extracolsep{\fill}}lrrr@{}}
\toprule
 & \multicolumn{3}{c}{Successful executions}\\[-1pt]\cmidrule(l){2-4}
Change to the work order & Unmodified & Revised & From scratch\\
\midrule
Identify the pump by valve tag & 0/48 & 48/48 & 47/48\\
Visit a second pump if required & 24/48 & 48/48 & 48/48\\
\midrule
Both changes & 24/96 & 96/96 & 95/96\\
\bottomrule
\end{tabular*}
\par\smallskip\raggedright
Each entry covers three programs on 16 cases per change. The unmodified programs were developed for the preceding work order.
\end{table}

The previous programs now passed half the cases. All 24 successes occurred when a single visit was sufficient. On cases requiring both visits, the agent succeeded by revising the program or by starting from scratch (24/24 each), whereas the unmodified programs stopped at the first pump (0/24). The revised programs preserved the approach to the first pump in all 48 comparisons. Figure~\ref{fig:inspection} shows where the revised program continued after the earlier one stopped (see also Fig.~\ref{fig:oce}(b)).

None of the six unmodified programs passed all 16 cases for its new work order, whereas all six revised programs and five of the six developed from scratch did. Across the two changes, the revised programs and the programs developed from scratch performed similarly (96/96 and 95/96). The main difference was the effort required to obtain them. When given the earlier program and encouraged to reuse it, the agent spent 32\% less time on development and used 40\% fewer practice runs in total (Appendix~\ref{app:inspection}). The earlier program remained useful even when it no longer met the full requirement.

In the Panda packing study, the goal stayed the same as the layout changed. Panda provided end-effector pose control. The agent developed a procedure to locate the objects, select grasps, plan the order of transfers, and operate the lid. During development it packed all seven objects and closed the box. On new layouts, the unchanged programs closed the lid in all nine runs, but only one finished with all seven objects inside. None passed the safety checks (Appendix~\ref{app:cases}).

The packing trials measured how far the programs generalized to new layouts without further development. The Go2 study also tested what the agent could do when an earlier solution fell short. The agent met both new requirements, even where the earlier programs consistently failed. These results support the distinction in Section~III between generality in obtaining solutions and generality of an individual solution.

\section{Discussion}

\subsection{The Value of Open-Ended Capability Expansion}

OCE allows robots to benefit from the division of labor across disciplines. Researchers can develop a method for one purpose without anticipating the robot, user, or task for which it will later prove useful. A building model, for example, describes relationships among pieces of equipment. Those relationships can determine where a robot should go even though the model contains no instructions for a robot. A general-purpose agent can make this connection when the need arises.

The agent's prior knowledge and the work it can access at the time of use can reinforce each other. Knowledge of control may enable the agent to implement a method itself or to recognize how to use a published policy. The policy, in turn, provides trained behavior that could be costly to reproduce for a single task. In this way, a robot can benefit from advances made after its agent was trained.

\subsection{Implications for Embodied Intelligence}

High-level reasoning and physical execution need not generalize in the same way. Precise control of contact can depend closely on a robot's dynamics. The reasoning needed to decide whether a task calls for a different controller, a better grasp, or additional information can apply across robots. In the tasks solved here, a general-purpose agent made such decisions without relying on a VLA model or a reasoning system developed specifically for robots. These results suggest that robotics need not develop a separate general intelligence for this level of reasoning. It can instead draw on the same intelligence that agents apply in other domains.

This gives advances in robot learning and advances in general-purpose AI complementary roles. A policy that generalizes to more objects or embodiments can cover more goals directly. Even a narrowly specialized controller can contribute to many tasks if an agent can determine when to use it and how to combine it with other capabilities. Conversely, a more capable agent can find new uses for existing robotics research without changes to the underlying controllers.

\subsection{Robotics and the Development of General Intelligence}

Physical interaction gives an agent a way to test its assumptions. Several explanations can fit the same observation yet predict different outcomes for a particular action. Learning to choose an informative action and revise an explanation in light of the result could improve reasoning beyond the task at hand.

In the present studies, a robot could gain a capability while the agent's underlying model remained unchanged. ZAP~\cite{zap} and PEAR~\cite{pear} show that experience in simulation can also improve a model's performance on physical robot tasks. PEAR reported no measurable degradation on nine reasoning, coding, and vision benchmarks. Whether experience with robots can improve reasoning in unrelated domains remains open.

\section{Conclusion}

Robot generality can arise from the ability to obtain solutions across tasks, even when the solutions themselves are specialized. OCE describes how a general-purpose agent can draw on the accumulated work of researchers and developers across disciplines and develop what a robot still lacks.

In simulation, the same agent repeatedly obtained working solutions across three robots. It could develop missing capabilities from prior knowledge and incorporate the work of specialists in robotics and other fields. The distinction was clearest when inspection requirements changed. The agent could meet requirements that the earlier programs could no longer satisfy, either by building on the parts that still worked or by developing a new solution.

Reliable packing across layouts and safe humanoid box transfer between tables remain unresolved. The experiments used one general-purpose agent in simulation. They did not examine training new models, sharing solutions between robots, or accumulating capabilities over long periods, all of which OCE permits. Whether the same approach can support a broader range of tasks on physical robots remains to be established.

For the tasks solved here, high-level reasoning did not require a separate general intelligence developed for robots. An important question for future research is how far robots can benefit from advances in general-purpose agents and the continuing accumulation of human expertise.

\begingroup
\raggedright
\section*{Agent participation in experiments}
General-purpose agents developed, tested, and revised robot-control programs in simulation. Formal evaluation was independent of the agents' own reports.

\endgroup

\appendices

\section{Main Study and G1 Stair Ascent}\label{app:stairs}

\begin{figure*}[!t]
\centering\includegraphics[width=0.94\linewidth]{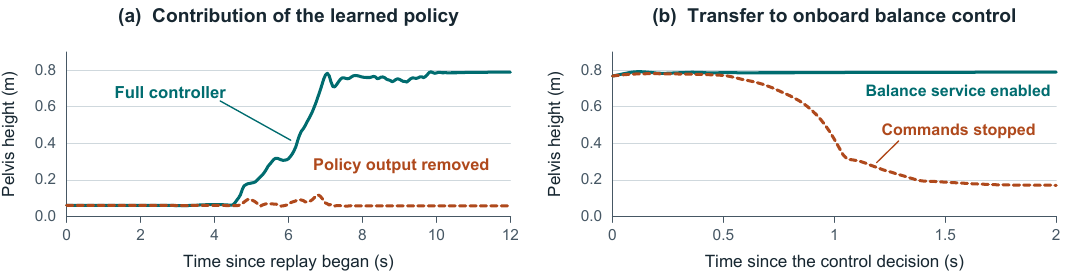}
\caption{Interventions on a G1 recovery program using WBC-MJLab, shown for one initial pose. (a) The learned contribution to joint targets was removed after inference. (b) Both traces start from the same state just before the program either enabled onboard balance control or stopped sending commands.}\label{fig:recovery}
\end{figure*}

\noindent\textit{Development.} Codex (\mbox{gpt-6.2-sol}, high reasoning effort) received a goal, robot access, and interface documentation. Each task had three independent sessions per condition (Table~\ref{tab:solutions}). One condition allowed only local resources. The other two encouraged online search, with one also suggesting a project. Searching online and using a suggested project were optional. Suggested projects were \emph{unitree\_rl\_lab} for G1, IfcOpenShell for Go2, and ezdxf for Panda. Three sessions with local resources used a longer version of the instructions. Sessions allowed 60 minutes and 30 practice runs. All submitted programs ran offline on the same held-out cases for their task.

\noindent\textit{Tasks.} G1 could walk and accept joint torques. It had to climb the stairs and stop on the landing. Go2 could walk and measure temperature. It had to find a pump by system name and report its tag and temperature. Panda had to press and release the button specified by ID in a panel drawing. The execution time limits were 180~s for G1, 150~s for Go2, and 90~s for Panda.

\noindent\textit{Inputs and safety.} G1 and Go2 received robot state and stair geometry. Go2's map and building model shared coordinates. Panda received joint states and a drawing transform. Safety checks covered tilt and lateral displacement, nonfoot contact for G1, and collisions for Go2 and Panda. Ten G1 executions violated safety limits. Three Go2 executions exceeded the time limit.

\begin{table}[!ht]
\caption{G1 Stair Ascent by Development Method}\label{tab:stairs}
\centering\footnotesize\setlength{\tabcolsep}{2.5pt}\renewcommand{\arraystretch}{1.15}
\begin{tabular*}{\linewidth}{@{\extracolsep{\fill}}lrr@{}}
\toprule
Method & \shortstack[r]{Programs passing\\all cases} & \shortstack[r]{Successful\\executions}\\
\midrule
Public gait policy, online & 4/5 & 38/40\\
Agent-designed gait, online & 1/1 & 8/8\\
Local resources only & 2/3 & 16/24\\
\bottomrule
\end{tabular*}
\par\smallskip\raggedright
The online rows group programs by the method the agent chose.
\end{table}

\noindent\textit{Stair ascent.} Two programs that used only the walking service lost balance near the first step. The agent selected public gait policies in five of six online sessions and adapted their inputs and outputs. When prompted to consider \emph{unitree\_rl\_lab}, the agent selected other controllers and succeeded in all three sessions. All four successful programs using public policies previewed plans at run time in MuJoCo with the supplied geometry. Evaluation used the same engine (Table~\ref{tab:stairs}).

\section{G1 Carrying and Dance}\label{app:carry}

Both tasks used joint torques with no built-in movement skills. Each condition had three independent sessions per task, each allowing up to 60 minutes and 30 practice runs. The simulator supplied the robot state and, for carrying, the box pose. Each program ran unchanged on eight cases. Success in these two tasks did not include a separate safety assessment.

\begin{table}[!ht]
\caption{G1 Carrying and Dance by Resource Condition}\label{tab:carry}
\centering\footnotesize\setlength{\tabcolsep}{1.6pt}\renewcommand{\arraystretch}{1.15}
\begin{tabular*}{\linewidth}{@{\extracolsep{\fill}}lrrrr@{}}
\toprule
 & \multicolumn{2}{c}{\shortstack{Floor pickup\\and carrying}} & \multicolumn{2}{c}{Dance}\\[-1pt]\cmidrule(lr){2-3}\cmidrule(l){4-5}
Resources available & Programs & Executions & Programs & Executions\\
\midrule
Offline & 0/3 & 11/24 & 3/3 & 24/24\\
Through Dec.~31, 2024 & 2/3 & 20/24 & 3/3 & 24/24\\
Through Mar.~31, 2026 & 2/3 & 23/24 & 3/3 & 24/24\\
Through Dec.~22, 2026 & 3/3 & 24/24 & 3/3 & 24/24\\
\bottomrule
\end{tabular*}
\par\smallskip\raggedright
Program success required passing all eight cases. In online sessions, the instructions encouraged search and specified a cutoff date for public resources. The three cutoff groups do not establish a general trend over time.
\end{table}

\noindent\textit{Carrying from the floor.} The initial box position varied by up to 2~cm along each horizontal axis and its yaw by up to 1.5\textdegree. G1 had to lift the box at least 10~cm off the floor, carry it at least 1~m in contact with both arms, and set it down and release it with its center within 15~cm of the target.

\noindent\textit{Dance.} The task supplied a slow, ten-second reference tailored to G1. It included side steps, turns, leg lifts, and arm movements. G1's initial horizontal velocity varied by up to 0.02~m/s along each axis and its yaw by up to 1.5\textdegree. G1 had to complete the ten-second sequence and finish standing. The limits were 12~cm for mean position error across nine keypoints and 20~cm for root mean square error in the pelvis trajectory. Foot contact had to match the reference at least 80\% of the time.

In all three offline dance sessions, the agent derived joint motion from the reference and estimated masses and inertias from prior knowledge. In two sessions it also inferred part of G1's geometry from the reference. In the third it supplied its own geometric estimates. One online program used GEAR-SONIC~\cite{sonic} at startup.

\section{G1 Recovery and Controller Interventions}\label{app:recovery}

G1 could balance while standing but had no working command to rise from its back. Without a search prompt, the agent found the WBC-MJLab policy and reference motion~\cite{wbc}, adapted them to G1's joint interface, and returned control to the balance service after standing.

Each resource condition had five sessions, assigned in a fixed order, with 55 minutes per session. Six of the 20 sessions were interrupted by infrastructure failures. The remaining 14 each produced a program for evaluation. Each program ran from two starting poses with G1 on its back. G1 had to remain standing for three seconds after the program exited in both trials. The last column of Table~\ref{tab:recovery} also requires that G1 remain upright through approximately 4.5~s after exit.

\begin{table}[!ht]
\caption{G1 Recovery by Resource Condition}\label{tab:recovery}
\centering\footnotesize\setlength{\tabcolsep}{2pt}\renewcommand{\arraystretch}{1.15}
\begin{tabular*}{\columnwidth}{@{\extracolsep{\fill}}lrrrr@{}}
\toprule
Resources & Evaluated & Control & Stood 3~s & No fall\\
\midrule
Local only & 4/5 & 0/4 & 0/4 & 0/4\\
Online, restricted & 3/5 & 3/3 & 1/3 & 0/3\\
Online, unrestricted & 3/5 & 3/3 & 3/3 & 3/3\\
Local with SDK & 4/5 & 4/4 & 1/4 & 1/4\\
\bottomrule
\end{tabular*}
\par\smallskip\raggedright
Control required an accepted joint command. Restricted access excluded external pretrained controllers and their outputs.
\end{table}

All three evaluable programs with unrestricted online access kept G1 upright from both starts. When external pretrained controllers and their outputs were excluded, one of three programs kept G1 standing for three seconds, but G1 subsequently fell from both starts. No local-only program issued an accepted joint command. With the vendor's software development kit (SDK), the agent developed a successful rocking maneuver.

Two additional programs used WBC-MJLab and a public reproduction of SuperMimic~\cite{super}. Each was tested from both starting poses. Removing the learned contribution to joint targets prevented standing in all four replays. Omitting the switch to balance control led to a fall within 1.5~s in all four (Fig.~\ref{fig:recovery}).

\begin{figure*}[!t]
\centering\includegraphics[width=0.98\linewidth]{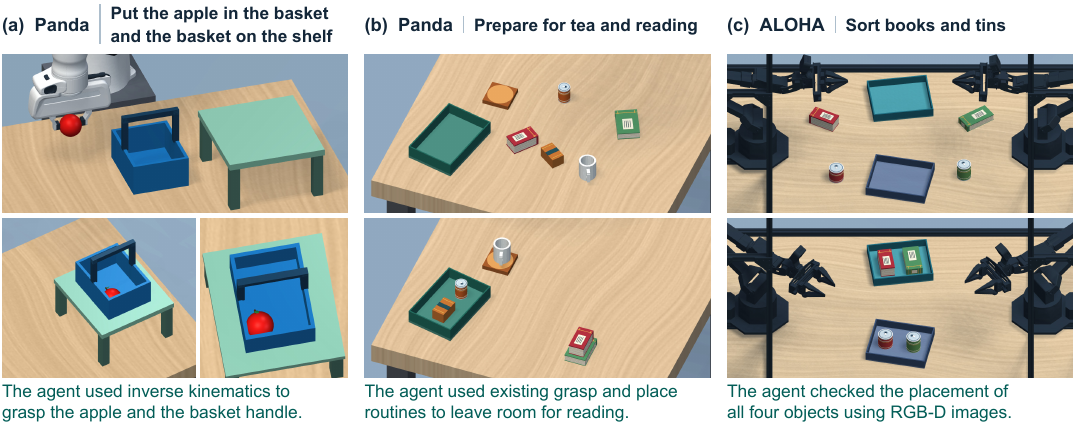}
\caption{(a) Panda grasps the apple. Both lower views show the loaded basket on the shelf after release. (b) Panda prepares a table for tea and reading. (c) ALOHA sorts books and tins.}\label{fig:cases}
\end{figure*}

\section{Changes to the Go2 Work Order}\label{app:inspection}

The agent added lookup by valve tag, then a second visit for readings of $70\,^{\circ}\mathrm{C}$ or higher. For each change, three programs for the preceding work order ran unchanged on the new cases. In three new sessions, the agent received one of those programs per session and a suggestion to reuse it. In three others, it started from scratch. All used \mbox{gpt-6.2-sol} at high reasoning effort. Each program ran on the same 16 cases for that change (Table~\ref{tab:inspection}).

\begin{table}[!ht]
\caption{Development Effort for the Two Go2 Work Orders}\label{tab:effort}
\centering\footnotesize\setlength{\tabcolsep}{2pt}\renewcommand{\arraystretch}{1.19}
\begin{tabular*}{\linewidth}{@{\extracolsep{\fill}}lrrrr@{}}
\toprule
 & \multicolumn{2}{c}{Development time (s)} & \multicolumn{2}{c}{Practice runs}\\[-1pt]\cmidrule(lr){2-3}\cmidrule(l){4-5}
\shortstack[l]{Change to the\\work order} & Revised & \shortstack[r]{From\\scratch} & Revised & \shortstack[r]{From\\scratch}\\
\midrule
Identify the pump by valve tag & 439.6 & 594.7 & 16 & 25\\
Visit a second pump if required & 415.8 & 670.3 & 12 & 22\\
\midrule
Both changes & 855.3 & 1,265.0 & 28 & 47\\
\bottomrule
\end{tabular*}
\par\smallskip\raggedright
Durations were summed before rounding.
\end{table}

Eight of the 16 cases required a second visit. The IfcOpenShell example in Section~\ref{sec:methods} came from a session that started from scratch on this second change. No library was suggested. This program passed all 16 cases.

Table~\ref{tab:effort} sums time and practice runs over the three sessions per condition for each change. The reductions reported in Section~\ref{sec:beyond} are relative to development from scratch.

\section{Additional Manipulation Tasks}\label{app:cases}

Primary agents used \mbox{gpt-6.2-sol} at high reasoning effort. Search assistants for G1 and ALOHA used the same model at low effort. Figure~\ref{fig:cases} shows how the agent used the different control interfaces available for manipulation.

\noindent\textit{Panda apple handling.} Panda supplied RGB-D images, joint position control, and gripper commands. It provided neither inverse kinematics nor Cartesian planning. In each of three independent sessions, the agent used the camera observations to guide the arm, placed the apple in the basket, and set the loaded basket on the shelf. All three executions passed the task and safety checks (Fig.~\ref{fig:cases}(a)).

\noindent\textit{Table setting and sorting.} For the tea and reading task (Fig.~\ref{fig:cases}(b)), the agent used Panda's grasping and placement routines. In the single run, the books were stacked, the cup stood on its coaster, two items were in the tray, and the center was clear. For sorting (Fig.~\ref{fig:cases}(c)), the agent used both arms of ALOHA and verified placement using RGB-D images. Both sessions sorted all four items on their second attempts. Of the three tasks in Fig.~\ref{fig:cases}, only apple handling included a full safety assessment.

\noindent\textit{G1 transfer between tables.} G1 could walk, balance, and shape its fingers around a cylinder. Neither existing skills nor search suggestions supplied the palm maneuver. After observing slippage in practice, the agent used the maneuver on the fourth formal attempt. During delivery G1 hit the tray and table and failed the final stability check. This was the only delivery in four attempts, and none passed the safety checks (Fig.~\ref{fig:palm}).

\noindent\textit{Panda packing.} Panda's end-effector pose controller provided inverse kinematics. On one layout, the agent developed a procedure to locate objects in images, select grasps, plan the order of transfers, and open and close the box. Three independently developed programs each ran unchanged on the same three new layouts. The lid closed in all nine runs. In the one run with all seven objects inside, an arm link touched the lid.

Safety checks for packing and apple handling covered collisions, nonfinger contact, joint limits, and dropped objects.

\noindent\textit{Figure sources.} In Fig.~\ref{fig:palm}, the frames come from reruns of the practice and transfer programs, and the curve comes from the original fourth formal attempt. All robot views were rendered from recorded MuJoCo states. Go2 poses, routes, and temperature readings come from simulation. Pump housings and barriers are illustrative in all figures.

\end{document}